\documentclass[10pt,twocolumn]{article}
\usepackage[a4paper,margin=0.8in,columnsep=0.25in]{geometry}
\usepackage{iftex}
\ifXeTeX
  \usepackage{fontspec}
\else
  \usepackage[T1]{fontenc}
  \usepackage[utf8]{inputenc}
  \usepackage{newtxtext}
\fi
\usepackage{microtype}
\usepackage{amsmath,amssymb}
\usepackage{booktabs}
\usepackage{tabularx}
\usepackage{array}
\usepackage{adjustbox}
\usepackage{graphicx}
\usepackage[most]{tcolorbox}
\usepackage{xcolor}
\usepackage{tikz}
\usetikzlibrary{positioning,arrows.meta}
\usepackage{pgfplots}
\pgfplotsset{compat=1.18}
\usepackage[font=small,labelfont=bf]{caption}
\usepackage[numbers,sort&compress]{natbib}
\usepackage[hidelinks]{hyperref}
\hypersetup{pdftitle={Heimdal: A PII Masking Model That Outperforms OpenAI's Privacy Filter and GLiNER2}, pdfauthor={Umair Mehmood Imam}}
\newcolumntype{Y}{>{\raggedright\arraybackslash}X}
\newcommand{\pf}{Heimdal}
\newcommand{\lab}[1]{\texttt{\small #1}}
\definecolor{heim}{HTML}{2F5BD3}
\definecolor{gl}{HTML}{8E9AAF}
\definecolor{oa}{HTML}{D9534F}
\definecolor{bd}{HTML}{E0A458}

\begin{document}
\twocolumn[{%
\noindent\includegraphics[height=0.55cm]{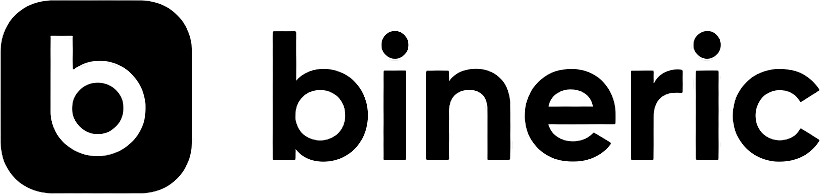}\hfill{\itshape December 2026}\par
\vspace{1.6em}
\begin{center}
{\fontsize{19}{24}\selectfont\bfseries \textsc{Heimdal}: A PII Masking Model That Outperforms\\[0.1em] OpenAI's Privacy Filter and GLiNER2\par}
\vspace{1.1em}
{\large Umair Mehmood Imam\par}
\vspace{0.35em}
{\small Founder, Bineric AI \qquad Assistant Professor, OsloMet -- Oslo Metropolitan University\\[0.15em] Oslo, Norway\par}
\end{center}
\vspace{0.4em}
\begin{tcolorbox}[enhanced, colback=heim!5, colframe=heim!5, boxrule=0pt, arc=7pt, left=16pt, right=16pt, top=11pt, bottom=9pt, fontupper=\small, before skip=0pt, after skip=8pt]
We present Bineric \textsc{Heimdal}, a model that masks personal data (PII) in text before it reaches any LLM, and puts the real values back in the answer, in 25 European languages. On REDACT, a third-party benchmark, in its 13 European languages, \pf{} leaves 7.9\% of personal-data characters visible, against 12.9\% for GLiNER2 and 16.0\% for OpenAI privacy-filter, and it is the lowest of all six models we tested in every one of the 13 languages. On every benchmark we used, it leaks less than GLiNER2 and at most half as much as OpenAI privacy-filter, including on Gretel multilingual and on nor-check, a new Norwegian benchmark. It is not best everywhere: bardsai v3 wins on Gretel English, its own training distribution, and all benchmarks are synthetic. We describe a fair evaluation protocol, report paired confidence intervals, and show where \pf{} still loses.

\medskip
\begin{tabular}{@{}l@{\hspace{0.6em}}l@{}}
{\color{heim}\bfseries Examples:} & {\color{heim}\url{https://github.com/binericai/heimdal-examples}}\\
{\color{heim}\bfseries Page:} & {\color{heim}\url{https://bineric.com/heimdal}}\\
{\color{heim}\bfseries Model card:} & {\color{heim}\url{https://huggingface.co/bineric/Heimdal}}\\
{\color{heim}\bfseries Correspondence:} & {\color{heim}\href{mailto:support@bineric.com}{support@bineric.com}}\\
\end{tabular}

\smallskip
{\footnotesize\itshape ORCID: 0009-0002-7892-9189.\quad The model weights are not released; \pf{} is available through the Bineric API.}
\end{tcolorbox}
\vspace{0.6em}
{%
\centering
\begin{tikzpicture}
\begin{axis}[
  ybar, bar width=4.2pt, width=\textwidth, height=3.9cm,
  enlarge x limits=0.04, ymin=0, ymax=36,
  ylabel={Leak (\%), lower is better}, ylabel style={font=\footnotesize},
  symbolic x coords={Average,Czech,Danish,Dutch,English,Finnish,French,German,Hungarian,Italian,Norwegian,Portuguese,Spanish,Swedish},
  xtick=data, xticklabel style={font=\footnotesize, rotate=30, anchor=north east, inner sep=1pt},
  yticklabel style={font=\footnotesize},
  legend style={font=\footnotesize, at={(0.5,1.03)}, anchor=south, draw=none, legend columns=-1, /tikz/every even column/.append style={column sep=0.8em}},
  area legend, ymajorgrids, grid style={gray!20}, axis lines*=left]
\addplot[fill=heim, draw=none] coordinates {(Average,7.9) (Czech,15.8) (Danish,5.0) (Dutch,5.1) (English,9.1) (Finnish,7.8) (French,6.2) (German,7.5) (Hungarian,6.1) (Italian,13.3) (Norwegian,7.0) (Portuguese,6.7) (Spanish,5.9) (Swedish,7.3)};
\addplot[fill=gl, draw=none] coordinates {(Average,12.9) (Czech,18.4) (Danish,9.7) (Dutch,10.1) (English,14.4) (Finnish,13.8) (French,10.9) (German,12.3) (Hungarian,15.4) (Italian,15.8) (Norwegian,12.3) (Portuguese,14.2) (Spanish,11.4) (Swedish,10.3)};
\addplot[fill=oa, draw=none] coordinates {(Average,16.0) (Czech,29.1) (Danish,15.8) (Dutch,7.7) (English,15.2) (Finnish,33.4) (French,11.6) (German,11.5) (Hungarian,18.1) (Italian,15.2) (Norwegian,21.3) (Portuguese,9.3) (Spanish,7.7) (Swedish,18.2)};
\legend{\textbf{\pf}, GLiNER2, OpenAI privacy-filter}
\end{axis}
\end{tikzpicture}

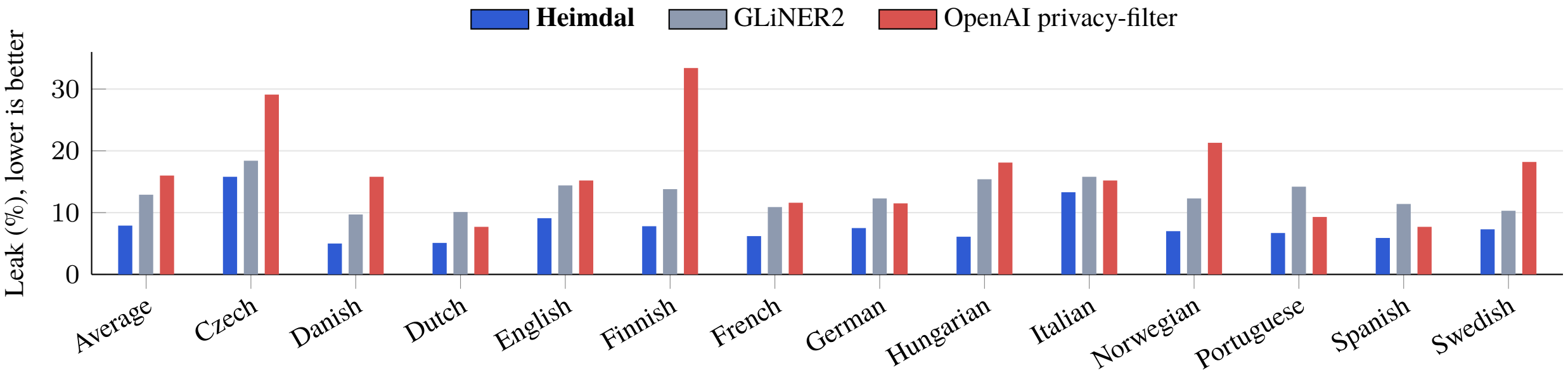
\captionof{figure}{Share of personal-data characters left visible on REDACT, a third-party benchmark, in its 13 European languages. \pf{} leaks the least in every language, and on average about half as much as OpenAI privacy-filter (7.9\% against 16.0\%).}\label{fig:headline}
}
\vspace{1em}
}]

\section{Introduction}

We built Bineric \pf{}, a PII masking model for 25 European languages, and compared it with the detectors many teams try first when they need to keep personal data out of LLM prompts: OpenAI privacy-filter~\cite{openaipf} and GLiNER2~\cite{zaratiana2025gliner2,gliner2pii}. On the 13 European languages of the REDACT benchmark~\cite{vats2026redact}, OpenAI privacy-filter leaves 16.0\% of personal-data characters unmasked and GLiNER2 12.9\%. \pf{} leaves 7.9\%, about half of OpenAI's, and is the lowest of all models we tested in each of the 13 languages, from Czech to Swedish (Figure~\ref{fig:headline}). The gap is widest where knowledge of a language and its identifier formats matters most: on nor-check, our own new Norwegian benchmark, \pf{} leaves 1.8\% visible against 23.6\% for the best alternative.

Organisations across Europe want to use hosted LLMs on complaints, support tickets, case files and patient letters, while keeping names, national identity numbers, accounts and addresses out of the provider's logs. The usual pattern is pseudonymisation at the boundary~\cite{lison2021anonymisation}: replace each personal value with a placeholder before the call, let the LLM work on placeholders, and restore the real values in the answer. The General Data Protection Regulation (GDPR) frames what counts: data that relates to a person and helps single them out~\cite{gdpr2016}. A filter that is strong in English but misses a German tax ID, a French social security number or a Greek AMKA does not protect a European user.

This paper makes three contributions:
\begin{enumerate}
\item \textbf{\pf{}}, a PII masking model offered as an API in front of any LLM (Section~\ref{sec:system}), and \textbf{a comparison} of \pf{} 0.3.0 with five open PII detectors on three third-party benchmarks, our new nor-check and 25 European languages, at character, entity, document and critical-identifier level, with paired bootstrap confidence intervals (Section~\ref{sec:results}).
\item \textbf{A fair evaluation protocol} for masking: each competitor runs with its own reference decoder, a documented label crosswalk and its default operating point, after checking that development-tuned points were no better, and we check our lead against the most conservative competitor at matched false-mask (Section~\ref{sec:protocol}).
\item \textbf{nor-check}, a 200-document Norwegian benchmark covering bokmål, nynorsk and mixed text, with a blind second annotation by a different model (Section~\ref{sec:norcheck}).
\end{enumerate}

\section{Heimdal in One Page}\label{sec:system}

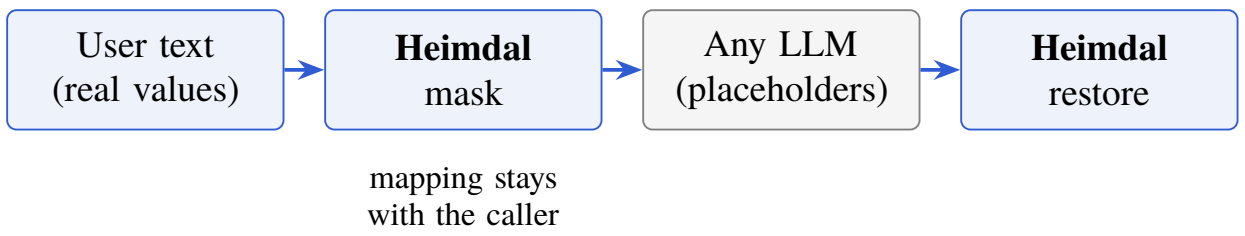
\begin{figure}[t]
\centering
\adjustbox{max width=\columnwidth}{%
\begin{tikzpicture}[node distance=0.3cm, box/.style={draw=heim, rounded corners=2pt, fill=heim!8, font=\footnotesize, align=center, minimum height=0.9cm, text width=1.85cm}, arr/.style={-{Stealth[length=2mm]}, thick, heim}]
\node[box] (u) {User text\\(real values)};
\node[box, right=of u] (m) {\textbf{\pf}\\mask};
\node[box, right=of m, draw=gray, fill=gray!8] (l) {Any LLM\\(placeholders)};
\node[box, right=of l] (r) {\textbf{\pf}\\restore};
\draw[arr] (u) -- (m); \draw[arr] (m) -- (l); \draw[arr] (l) -- (r);
\node[font=\scriptsize, below=0.15cm of m, text width=2.6cm, align=center] {mapping stays\\with the caller};
\end{tikzpicture}}
\caption{Mask, call any LLM, restore. The LLM never sees the personal values.}\label{fig:flow}
\end{figure}

\pf{} is a PII masking model, offered as an API in front of any LLM (Figure~\ref{fig:flow}). It covers 25 European languages, counting Norwegian bokmål and nynorsk separately. A \emph{mask} call returns the text with placeholders such as \lab{[PERSON\_1]} or \lab{[ID\_CODE\_1]} and a mapping from placeholders to values, which stays with the caller. The masked text goes to any LLM. A \emph{restore} call, or the caller's own code, puts the values back into the answer, also while it streams. A person keeps the same placeholder for a whole conversation, so the LLM can still reason about who did what. If a text cannot be masked, the call fails rather than returning the text unmasked. Table~\ref{tab:examples} shows real output in six languages.

\begin{table*}[t]
\centering
\caption{Real \pf{} output (standard policy) in six languages, with each country's national identifier. All people and numbers are invented.}\label{tab:examples}
\footnotesize
\begin{tabularx}{\textwidth}{@{}lYY@{}}
\toprule
Language & What the user writes & What the LLM sees\\
\midrule
German & Guten Tag, ich bin Lukas Schmidt, Steuer-ID 12 345 678 901. Bitte überweisen Sie die Erstattung auf DE89 3704 0044 0532 0130 00. & Guten Tag, ich bin [PERSON\_1], Steuer-ID [ID\_CODE\_1]. Bitte überweisen Sie die Erstattung auf [ACCOUNT\_1].\\
French & Bonjour, je suis Camille Dubois, née le 14/03/1988. Mon numéro de sécurité sociale est 2 88 03 75 115 042 87, appelez-moi au 06 12 34 56 78. & Bonjour, je suis [PERSON\_1], née le [DATE\_OF\_BIRTH\_1]. Mon numéro de sécurité sociale est [ID\_CODE\_1], appelez-moi au [PHONE\_1].\\
Spanish & Hola, soy Javier Martínez López, DNI 12345678Z. Vivo en Calle Mayor 15, 28013 Madrid. Mi tarjeta 4111 1111 1111 1111 fue cobrada dos veces. & Hola, soy [PERSON\_1], DNI [ID\_CODE\_1]. Vivo en [ADDRESS\_1]. Mi tarjeta [CARD\_1] fue cobrada dos veces.\\
Polish & Dzień dobry, nazywam się Piotr Kowalski, PESEL 85031207159. Proszę o kontakt pod numerem 501 234 567. & Dzień dobry, nazywam się [PERSON\_1], PESEL [ID\_CODE\_1]. Proszę o kontakt pod numerem [PHONE\_1].\\
Dutch & Hallo, ik ben Sanne de Vries, BSN 123456782. Mijn wachtwoord is Zomer2026! en ik kan niet meer inloggen. & Hallo, ik ben [PERSON\_1], BSN [ID\_CODE\_1]. Mijn wachtwoord is [SECRET\_1] en ik kan niet meer inloggen.\\
Italian & Buongiorno, sono Giulia Rossi, codice fiscale RSSGLI85M41H501Z. La mia email è giulia.rossi@example.it e il mio IBAN è IT60 X054 2811 1010 0000 0123 456. & Buongiorno, sono [PERSON\_1], codice fiscale [ID\_CODE\_1]. La mia email è [EMAIL\_1] e il mio IBAN è [ACCOUNT\_1].\\
\bottomrule
\end{tabularx}
\end{table*}

\paragraph{What is masked.} Under the \emph{standard} policy, used for every result in this paper, \pf{} masks names, dates of birth, usernames, national identity, passport, tax and social security numbers, phone numbers, e-mail, postal and IP addresses, licence plates, account and card numbers, card security codes, passwords, one-time codes, API keys and tokens, and \emph{personal places}: a place that identifies someone because it is their home or workplace. The \emph{strict} policy also masks health, beliefs, union membership, sexuality, criminal records and organisations, and is the recommended setting for health, HR and legal text. Callers can choose labels and add their own patterns and allow lists.

\paragraph{Personal and public places.} A place is personal data only when it points to a person. In ``I work at our office in Lyon'' the town is masked, because it narrows down who the writer is; in ``we meet at Lyon Part-Dieu station'' it stays, so the LLM still knows what the text is about. Public places, stops and routes are recognised but never masked. No competitor in this study makes this distinction, and it is one reason for the gap on nor-check (Section~\ref{sec:why}).

\section{Evaluation Protocol}\label{sec:protocol}

\subsection{Benchmarks}

Table~\ref{tab:bench} lists the benchmarks. \pf{} was not trained on any of them. REDACT covers 25 languages; we use the 13 that are European languages \pf{} supports, 100 documents each, sampled from the full release with stratification by domain and difficulty (seed 7). For the 11 supported languages that no third-party benchmark covers, we report an in-distribution held-out split. These rows are an in-distribution sanity check, not an independent benchmark, and we mark them wherever they appear.

\begin{table*}[t]
\centering
\caption{Benchmarks.}\label{tab:bench}
\footnotesize
\begin{tabularx}{\textwidth}{@{}p{2.8cm}rp{3.6cm}Y@{}}
\toprule
Set & Docs & Languages & Origin and status\\
\midrule
REDACT~\cite{vats2026redact} & 1,300 & cs da de en es fi fr hu it nl no pt sv & Third-party, synthetic, systematically controlled. 100 documents per language, stratified by domain and difficulty.\\
Gretel multilingual~\cite{gretelmulti} & 1,050 & de en es fr it nl sv & Third-party, synthetic, finance domain. Test split, 150 per language, stratified by document type.\\
Gretel English~\cite{gretelen} & 1,000 & en & Third-party, synthetic. Test split. In-distribution for bardsai v3, which was trained on its training split.\\
nor-check (new) & 200 & nb 110, nn 70, mixed 20 & New Norwegian benchmark (Section~\ref{sec:norcheck}). Never used for training.\\
Held-out split & 660 & bg et el hr lt lv pl ro sk sl sr & In-distribution for \pf. Sanity check only.\\
\bottomrule
\end{tabularx}
\end{table*}

\subsection{Metrics}\label{sec:metrics}

All metrics use the standard policy. A gold span is \emph{must-mask} if its label is masked at that level, and a predicted span masks its characters if its (crosswalked) label is masked.
\begin{itemize}
\item \textbf{Character leak}: share of must-mask characters left visible (lower is better). This is the headline metric: what matters for privacy is what stays visible~\cite{pilan2022tab}.
\item \textbf{Entity leak}: share of must-mask entities with any character visible. A partly masked name still leaks.
\item \textbf{Clean-document rate}: share of documents with at least one must-mask entity in which every must-mask character is masked.
\item \textbf{Critical misses}: missed national identifiers, other ID codes, accounts, cards and secrets, out of their total.
\item \textbf{False-mask}: share of characters outside every gold span that were masked. Over-masking costs utility, not privacy, but a detector that masks everything is useless.
\end{itemize}
Confidence intervals come from a paired bootstrap~\cite{efron1993,koehn2004}: documents are resampled with replacement within each language, 2,000 replicates, seed 0, and we report the 95\% percentile interval of the difference. Character metrics were computed by two independent implementations and checked to be identical. All \pf{} results were computed by running release 0.3.0 directly; the hosted API serves the same release, but its output is not identical: on Gretel multilingual we measured 12.9\% character leak through the API against 11.4\% for the direct run, still the lowest of all models.

\subsection{Competitors and fairness}\label{sec:competitors}

We compare with GLiNER2 PII multi~\cite{gliner2pii}, OpenAI privacy-filter~\cite{openaipf}, bardsai EU PII v1 and v3~\cite{bardsaiv1,bardsaiv3} and tabularis EU PII safeguard~\cite{tabularis}. GLiNER~\cite{zaratiana2024gliner} and GLiNER2~\cite{zaratiana2025gliner2} match spans to label descriptions given at inference time; OpenAI privacy-filter is a token classifier with eight categories and a reference constrained decoder; the bardsai and tabularis models are token classifiers for EU languages. We tried to give each one its best fair chance:
\begin{itemize}
\item \textbf{Reference decoders.} OpenAI privacy-filter runs with a port of its reference constrained Viterbi decoder, verified identical to the reference on 300 sequences, with the shipped default biases. bardsai v3 uses a line-by-line re-implementation of the word-level decoder in its repository. bardsai v1 and tabularis use the Hugging Face ``simple'' aggregation. GLiNER2 is queried with its own trained label names plus extra labels for account, tax and card security fields.
\item \textbf{Crosswalks.} Each competitor label is mapped to ours. Labels with no counterpart (URLs, amounts, generic dates) are kept unmasked and recorded. A sensitivity check that masks every emitted span does not change the picture: bardsai v1 then reaches 4.92\% leak on REDACT, but at 6.2\% false-mask and while masking most public places in Norwegian text.
\item \textbf{Operating points.} For every competitor we also selected an operating point (threshold or bias) on our own development set (in-distribution for \pf), as the lowest development leak with false-mask at most ours. These were worse than the defaults on the benchmarks for every competitor, so defaults are reported. As analysis only, we also trace test-set curves for OpenAI privacy-filter, the bardsai models and tabularis, and compare bardsai v3, the most conservative of them, at our false-mask rate (Section~\ref{sec:lose}). GLiNER2 already masks more non-personal characters than \pf{} at its default (2.21\% against 1.82\% on REDACT).
\item \textbf{Label coverage.} No competitor has a personal-place label, and some lack plates or IDs. We additionally report entity leak over the labels each model supports.
\end{itemize}

\section{Results}\label{sec:results}

\subsection{Main comparison}

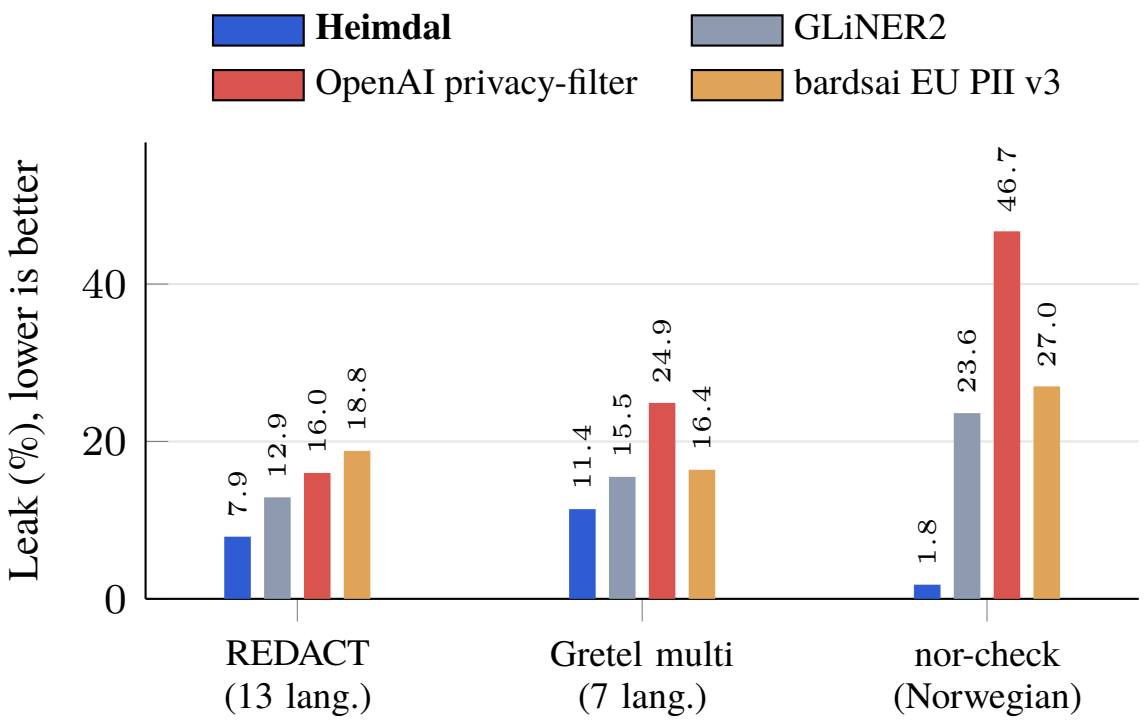
\begin{figure}[t]
\centering
\begin{tikzpicture}
\begin{axis}[
  ybar=2.5pt, bar width=5pt, width=\columnwidth, height=4.6cm,
  enlarge x limits=0.22, ymin=0, ymax=58,
  ylabel={Leak (\%), lower is better}, ylabel style={font=\footnotesize},
  symbolic x coords={REDACT (13 lang.),Gretel multi (7 lang.),nor-check (Norwegian)},
  xtick=data, xticklabel style={font=\scriptsize, text width=1.9cm, align=center},
  yticklabel style={font=\footnotesize},
  nodes near coords, nodes near coords style={font=\tiny, rotate=90, anchor=west, /pgf/number format/.cd, fixed, fixed zerofill, precision=1},
  area legend,
  legend style={font=\scriptsize, at={(0.5,1.04)}, anchor=south, draw=none, legend columns=2, /tikz/every even column/.append style={column sep=0.8em}},
  legend cell align=left, ymajorgrids, grid style={gray!20}, axis lines*=left]
\addplot[fill=heim, draw=none] coordinates {(REDACT (13 lang.),7.9) (Gretel multi (7 lang.),11.4) (nor-check (Norwegian),1.8)};
\addplot[fill=gl, draw=none] coordinates {(REDACT (13 lang.),12.9) (Gretel multi (7 lang.),15.5) (nor-check (Norwegian),23.6)};
\addplot[fill=oa, draw=none] coordinates {(REDACT (13 lang.),16.0) (Gretel multi (7 lang.),24.9) (nor-check (Norwegian),46.7)};
\addplot[fill=bd, draw=none] coordinates {(REDACT (13 lang.),18.8) (Gretel multi (7 lang.),16.4) (nor-check (Norwegian),27.0)};
\legend{\textbf{\pf}, GLiNER2, OpenAI privacy-filter, bardsai EU PII v3}
\end{axis}
\end{tikzpicture}
\caption{Share of personal-data characters left visible on two third-party benchmarks (REDACT, Gretel) and our new Norwegian benchmark (nor-check). \pf{} is lowest on all three.}\label{fig:bench}
\end{figure}

Figure~\ref{fig:bench} and Table~\ref{tab:main} give character and entity leak. \pf{} 0.3.0 has the lowest character and entity leak on REDACT, Gretel multilingual and nor-check: on REDACT 7.9\% against 12.9\% for the best competitor, on Gretel multilingual 11.4\% against 15.5\%, on nor-check 1.8\% against 23.6\%. On Gretel English, bardsai v3, trained on Gretel English data, leaks 1.5\% against our 2.3\%; \pf{} is second there, more than 8 points ahead of every other competitor. On nor-check, part of the gap comes from personal places, which no competitor supports; restricted to the labels each model supports, entity leak on nor-check is 2.9\% for \pf{} against 12.9\% for GLiNER2 and 14.7\% for bardsai v3. The ranking is unchanged.

\begin{table*}[t]
\centering
\caption{Leak at default operating points, character / entity (\%, lower is better). Bold: lowest per set.}\label{tab:main}
\footnotesize
\begin{tabular}{@{}lcccc@{}}
\toprule
Model & REDACT (13 languages) & Gretel multilingual & nor-check & Gretel English\\
\midrule
\textbf{\pf{} 0.3.0} & \textbf{7.86 / 10.87} & \textbf{11.35 / 18.86} & \textbf{1.80 / 2.86} & 2.28 / 3.92\\
GLiNER2 PII multi & 12.94 / 15.30 & 15.49 / 19.80 & 23.55 / 27.71 & 11.98 / 11.49\\
OpenAI privacy-filter & 16.04 / 20.75 & 24.91 / 33.64 & 46.70 / 53.43 & 11.17 / 14.33\\
bardsai EU PII v3 & 18.75 / 24.10 & 16.40 / 23.60 & 26.98 / 27.71 & \textbf{1.50 / 2.69}$^\dagger$\\
bardsai EU PII v1 & 21.34 / 22.88 & 45.59 / 42.66 & 31.26 / 32.00 & 24.71 / 20.39\\
tabularis EU PII safeguard & 39.76 / 56.76 & 38.23 / 52.46 & 36.99 / 48.29 & 12.00 / 20.78\\
\bottomrule
\multicolumn{5}{@{}l}{\footnotesize $^\dagger$ In-distribution for bardsai v3.}
\end{tabular}
\end{table*}

Table~\ref{tab:doc} turns to whole documents and critical identifiers. On REDACT, Gretel multilingual and nor-check, \pf{} has the highest clean-document rate: 92.8\% of nor-check documents with personal data come out fully masked, against 47.8\% for the best competitor; on Gretel multilingual 67.7\% against 59.5\%; on REDACT 48.1\% against 34.8\%. It misses the fewest critical identifiers on nor-check (4 of 47, against 11 to 20) and Gretel multilingual (19 of 367, against 35 to 115). On REDACT it misses 808 of 3,816, fewer than GLiNER2 (892) and OpenAI privacy-filter (1,252), but more than bardsai v1 (655; Section~\ref{sec:lose}).

\begin{table*}[t]
\centering
\caption{Clean-document rate (\%, higher is better) / false-mask (\%) / critical identifiers missed, default operating points. Bold: best clean-document rate and fewest misses per set.}\label{tab:doc}
\footnotesize
\begin{tabular}{@{}lcccc@{}}
\toprule
Model & REDACT & Gretel multilingual & nor-check & Gretel English\\
\midrule
\textbf{\pf{} 0.3.0} & \textbf{48.1} / 1.82 / 808 & \textbf{67.7} / 1.85 / \textbf{19} & \textbf{92.8} / 0.43 / \textbf{4} & 86.7 / 1.02 / 51\\
GLiNER2 PII multi & 34.8 / 2.21 / 892 & 59.5 / 2.15 / 74 & 43.5 / 1.35 / 15 & 66.7 / 1.70 / 235\\
OpenAI privacy-filter & 26.2 / 5.61 / 1252 & 36.0 / 2.61 / 73 & 22.5 / 2.26 / 15 & 62.4 / 2.58 / 297\\
bardsai EU PII v3 & 20.8 / 1.03 / 2086 & 59.1 / 0.98 / 43 & 47.8 / 0.55 / 12 & \textbf{90.4} / 0.38 / \textbf{47}\\
bardsai EU PII v1 & 21.4 / 2.04 / \textbf{655} & 18.9 / 5.11 / 35 & 38.4 / 0.86 / 11 & 47.0 / 1.84 / 140\\
tabularis EU PII safeguard & 4.1 / 1.21 / 1971 & 26.4 / 0.86 / 115 & 28.3 / 0.55 / 20 & 45.8 / 0.80 / 286\\
\midrule
Critical identifiers in set & 3,816 & 367 & 47 & 1,709\\
\bottomrule
\end{tabular}
\end{table*}

Table~\ref{tab:ci} gives paired intervals against the strongest competitor on each set. On REDACT and nor-check both character and entity leak are significantly lower. On Gretel multilingual the character-leak lead is significant; entity leak is 0.95 points lower, but that interval includes zero. On Gretel English the difference is significant in bardsai v3's favour.

\begin{table}[t]
\centering
\caption{Paired bootstrap differences in leak (\pf{} minus the strongest competitor, percentage points, 95\% CI). Negative favours \pf. G2 = GLiNER2, B3 = bardsai v3.}\label{tab:ci}
\footnotesize
\setlength{\tabcolsep}{3pt}
\adjustbox{max width=\linewidth}{%
\begin{tabular}{@{}llcc@{}}
\toprule
Set & vs. & Character leak & Entity leak\\
\midrule
REDACT & G2 & $-5.08$ [$-5.76$, $-4.38$] & $-4.42$ [$-5.28$, $-3.59$]\\
Gretel multi & G2 & $-4.15$ [$-6.31$, $-2.12$] & $-0.95$ [$-3.07$, $+1.19$]\\
nor-check & G2 & $-21.75$ [$-27.52$, $-16.19$] & $-24.86$ [$-29.17$, $-20.72$]\\
Gretel EN & B3 & $+0.77$ [$+0.21$, $+1.36$] & $+1.23$ [$+0.40$, $+2.12$]\\
\bottomrule
\end{tabular}}
\end{table}

\subsection{Every European language}

\begin{figure}[t]
\centering
\begin{tikzpicture}
\begin{axis}[
  width=0.95\columnwidth, height=10.6cm, xmin=0, xmax=62,
  xlabel={Character leak (\%), lower is better}, xlabel style={font=\footnotesize},
  symbolic y coords={Slovenian,Slovak,Serbian,Romanian,Polish,Lithuanian,Latvian,Greek,Estonian,Croatian,Bulgarian,Nynorsk,Bokmaal,Swedish,Spanish,Portuguese,Norwegian,Italian,Hungarian,German,French,Finnish,English,Dutch,Danish,Czech},
  ytick={Slovenian,Slovak,Serbian,Romanian,Polish,Lithuanian,Latvian,Greek,Estonian,Croatian,Bulgarian,Nynorsk,Bokmaal,Swedish,Spanish,Portuguese,Norwegian,Italian,Hungarian,German,French,Finnish,English,Dutch,Danish,Czech}, yticklabels={Slovenian,Slovak,Serbian,Romanian,Polish,Lithuanian,Latvian,Greek,Estonian,Croatian,Bulgarian,Nynorsk,Bokmål,Swedish,Spanish,Portuguese,Norwegian,Italian,Hungarian,German,French,Finnish,English,Dutch,Danish,Czech}, yticklabel style={font=\scriptsize}, xticklabel style={font=\footnotesize},
  enlarge y limits=0.025, xmajorgrids, grid style={gray!20},
  only marks, legend style={font=\scriptsize, at={(0.98,0.98)}, anchor=north east, draw=none, fill=white},
  legend cell align=left]
\addplot[mark=*, mark size=1.9pt, color=heim] coordinates {(15.8,Czech) (5.0,Danish) (5.1,Dutch) (9.1,English) (7.8,Finnish) (6.2,French) (7.5,German) (6.1,Hungarian) (13.3,Italian) (7.0,Norwegian) (6.7,Portuguese) (5.9,Spanish) (7.3,Swedish) (1.8,Bokmaal) (1.0,Nynorsk) (0.6,Bulgarian) (0.1,Croatian) (0.7,Estonian) (0.3,Greek) (2.6,Latvian) (0.2,Lithuanian) (0.0,Polish) (0.1,Romanian) (0.1,Serbian) (1.3,Slovak) (0.0,Slovenian)};
\addplot[mark=triangle*, mark size=2pt, color=gl] coordinates {(18.4,Czech) (9.7,Danish) (10.1,Dutch) (14.4,English) (13.8,Finnish) (10.9,French) (12.3,German) (15.4,Hungarian) (15.8,Italian) (12.3,Norwegian) (14.2,Portuguese) (11.4,Spanish) (10.3,Swedish) (20.4,Bokmaal) (28.8,Nynorsk) (7.5,Bulgarian) (3.7,Croatian) (5.6,Estonian) (4.1,Greek) (7.8,Latvian) (6.6,Lithuanian) (6.9,Polish) (4.3,Romanian) (5.1,Serbian) (5.1,Slovak) (7.7,Slovenian)};
\addplot[mark=square*, mark size=1.7pt, color=oa] coordinates {(29.1,Czech) (15.8,Danish) (7.7,Dutch) (15.2,English) (33.4,Finnish) (11.6,French) (11.5,German) (18.1,Hungarian) (15.2,Italian) (21.3,Norwegian) (9.3,Portuguese) (7.7,Spanish) (18.2,Swedish) (39.2,Bokmaal) (59.5,Nynorsk) (10.2,Bulgarian) (13.8,Croatian) (21.7,Estonian) (29.2,Greek) (21.4,Latvian) (23.2,Lithuanian) (16.5,Polish) (16.0,Romanian) (13.6,Serbian) (17.5,Slovak) (14.2,Slovenian)};
\legend{\pf, GLiNER2, OpenAI privacy-filter}
\end{axis}
\end{tikzpicture}
\caption{Character leak in 26 test slices covering 25 languages (bokmål and nynorsk counted separately). Top 13: REDACT; Bokmål and Nynorsk: nor-check; bottom 11: in-distribution held-out split (sanity check only). Norwegian appears both in REDACT and in nor-check.}\label{fig:lang}
\end{figure}
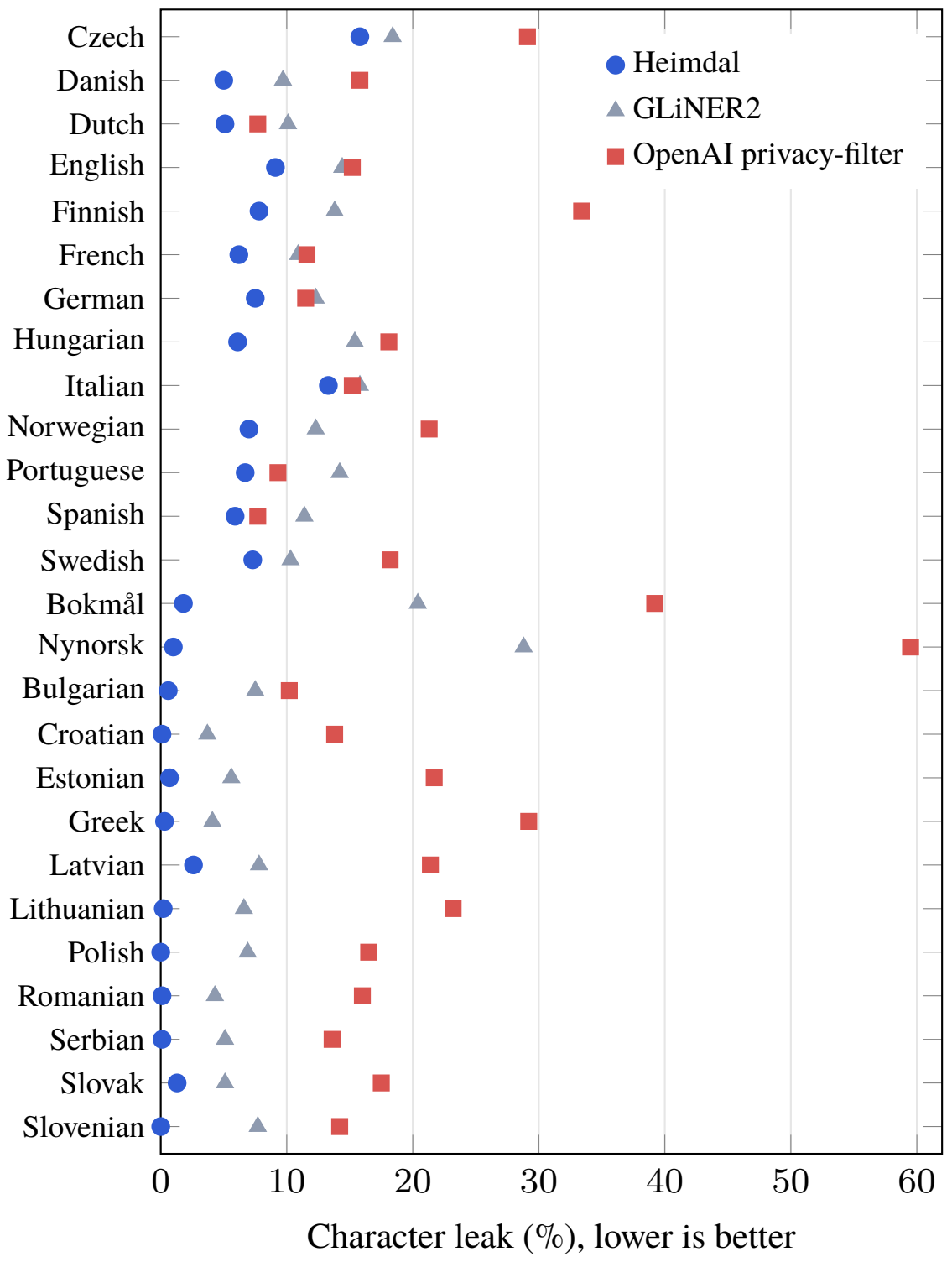

Figure~\ref{fig:lang} and Table~\ref{tab:lang} give character leak in all 25 languages (counting Norwegian bokmål and nynorsk separately). \pf{} leaks less than OpenAI privacy-filter and GLiNER2 in every one of them. On the 13 REDACT languages it is the lowest of all models, with the largest margins over OpenAI privacy-filter in Finnish (7.8\% against 33.4\%), Norwegian (7.0\% against 21.3\%) and Czech (15.8\% against 29.1\%).

\begin{table}[t]
\centering
\caption{Character leak by language (\%, lowest in bold). R = REDACT, N = nor-check, H = held-out split, in-distribution for \pf. bardsai v3 is shown on third-party sets only.}\label{tab:lang}
\footnotesize
\setlength{\tabcolsep}{3.5pt}
\begin{tabular}{@{}llcccc@{}}
\toprule
Language & Set & \pf & GLiNER2 & OpenAI & bardsai v3\\
\midrule
Czech & R & \textbf{15.8} & 18.4 & 29.1 & 29.1\\
Danish & R & \textbf{5.0} & 9.7 & 15.8 & 14.5\\
Dutch & R & \textbf{5.1} & 10.1 & 7.7 & 13.8\\
English & R & \textbf{9.1} & 14.4 & 15.2 & 22.3\\
Finnish & R & \textbf{7.8} & 13.8 & 33.4 & 19.4\\
French & R & \textbf{6.2} & 10.9 & 11.6 & 19.0\\
German & R & \textbf{7.5} & 12.3 & 11.5 & 17.9\\
Hungarian & R & \textbf{6.1} & 15.4 & 18.1 & 17.6\\
Italian & R & \textbf{13.3} & 15.8 & 15.2 & 23.5\\
Norwegian & R & \textbf{7.0} & 12.3 & 21.3 & 20.0\\
Portuguese & R & \textbf{6.7} & 14.2 & 9.3 & 16.2\\
Spanish & R & \textbf{5.9} & 11.4 & 7.7 & 15.1\\
Swedish & R & \textbf{7.3} & 10.3 & 18.2 & 16.8\\
\midrule
Bokmål & N & \textbf{1.8} & 20.4 & 39.2 & 25.3\\
Nynorsk & N & \textbf{1.0} & 28.8 & 59.5 & 27.6\\
\midrule
Bulgarian & H & \textbf{0.6} & 7.5 & 10.2 & --\\
Croatian & H & \textbf{0.1} & 3.7 & 13.8 & --\\
Estonian & H & \textbf{0.7} & 5.6 & 21.7 & --\\
Greek & H & \textbf{0.3} & 4.1 & 29.2 & --\\
Latvian & H & \textbf{2.6} & 7.8 & 21.4 & --\\
Lithuanian & H & \textbf{0.2} & 6.6 & 23.2 & --\\
Polish & H & \textbf{0.0} & 6.9 & 16.5 & --\\
Romanian & H & \textbf{0.1} & 4.3 & 16.0 & --\\
Serbian & H & \textbf{0.1} & 5.1 & 13.6 & --\\
Slovak & H & \textbf{1.3} & 5.1 & 17.5 & --\\
Slovenian & H & \textbf{0.0} & 7.7 & 14.2 & --\\
\bottomrule
\end{tabular}
\end{table}

Entity leak tells the same story on REDACT (Table~\ref{tab:redact}): \pf{} is lowest in 12 of the 13 languages, and its pooled entity leak is 10.9\%, against 15.3\% for GLiNER2. The exception is Hungarian, where GLiNER2's entity leak is 16.6\% against our 18.3\%, although our Hungarian character leak is less than half of GLiNER2's.

\begin{table*}[t]
\centering
\caption{REDACT entity leak by language (\%, 100 documents each). Bold: lowest per language.}\label{tab:redact}
\footnotesize
\adjustbox{max width=\linewidth}{%
\begin{tabular}{@{}l*{13}{c}@{}}
\toprule
 & cs & da & de & en & es & fi & fr & hu & it & nl & no & pt & sv\\
\midrule
\textbf{\pf{} 0.3.0} & \textbf{15.3} & \textbf{5.8} & \textbf{10.0} & \textbf{14.0} & \textbf{10.1} & \textbf{8.8} & \textbf{10.0} & 18.3 & \textbf{12.0} & \textbf{8.5} & \textbf{7.3} & \textbf{12.0} & \textbf{8.9}\\
GLiNER2 PII multi & 18.9 & 12.5 & 16.7 & 19.8 & 14.8 & 17.2 & 14.9 & \textbf{16.6} & 13.6 & 13.6 & 13.3 & 14.3 & 12.9\\
OpenAI privacy-filter & 28.8 & 20.6 & 17.5 & 18.8 & 13.3 & 39.4 & 18.8 & 25.2 & 14.6 & 12.9 & 27.0 & 14.4 & 21.8\\
bardsai EU PII v3 & 30.3 & 17.5 & 25.9 & 31.6 & 22.7 & 22.9 & 23.7 & 27.3 & 23.9 & 20.2 & 23.6 & 24.4 & 19.6\\
bardsai EU PII v1 & 27.7 & 17.7 & 24.6 & 32.7 & 21.8 & 19.5 & 22.2 & 22.4 & 22.1 & 19.0 & 20.4 & 27.3 & 19.7\\
tabularis & 57.8 & 59.4 & 57.2 & 67.1 & 52.2 & 56.9 & 54.8 & 55.3 & 52.1 & 55.0 & 59.4 & 52.3 & 58.3\\
\bottomrule
\end{tabular}}
\end{table*}

\section[nor-check]{\raggedright nor-check: A New Norwegian Benchmark}\label{sec:norcheck}

Norwegian is a hard case for PII detection: two written standards (bokmål and nynorsk), widespread dialect writing, national identifiers with check digits, and few public resources. We are not aware of a Norwegian PII benchmark that covers nynorsk, dialect and LLM-style prompts, so we built nor-check.

\paragraph{Contents.} 200 documents: chats (80), e-mails and letters (22), SMS and Slack messages (20), transcripts (16), PDF text (12), tickets (10), JSON (10) and 30 hard negatives that contain only places, routes, public figures, order numbers or general health talk. The texts were written by an LLM under our annotation guide; identifiers were then filled from a seeded generator so that national identity, account and card numbers are checksum-valid. Transcripts include spoken forms of identifiers. The set has 350 must-mask entities, including 58 personal places and 47 critical identifiers, plus 229 public place and route spans that must stay visible. No document shares a lowercased word 8-gram with our training or development data.

\paragraph{Blind second annotation.} A model from a different vendor annotated all 200 texts blind, from the raw text and the annotation guide. Agreement with our labels was 0.951 exact-span F1, and character-level mask/keep agreement under the standard policy was Cohen's $\kappa = 0.978$~\cite{cohen1960}. The lowest agreement was on strict-only labels (criminal records, health, demographics). We adjudicated the 11 documents where masking differed and changed two spans.

\paragraph{Results.} Table~\ref{tab:nor} shows nor-check by language and label. \pf{} leaks 1.8\% in bokmål, 1.0\% in nynorsk and 4.9\% in mixed or dialect text, while competitors leak 20 to 60\% and are weakest on nynorsk or mixed text. The mixed slice is small (20 documents, 31 must-mask entities), so one entity moves it by several points. \pf{} masks every account, address, card, date of birth, e-mail, national identity number, IP address, plate, person, phone, secret and username in the set. Its remaining misses are four of 20 case and employee numbers and six of 58 personal places. Competitors leak 91 to 100\% of personal places, and miss 17 to 33\% of national identity numbers, 21 to 42\% of phone numbers and 40 to 80\% of licence plates (only 5 plates in the set, so these shares are coarse).

\begin{table}[t]
\centering
\caption{nor-check: character leak by language and entity leak for selected labels (\%; $n$ = entities). G2 = GLiNER2, OPF = OpenAI privacy-filter, B1/B3 = bardsai v1/v3, Tab = tabularis.}\label{tab:nor}
\footnotesize
\setlength{\tabcolsep}{3pt}
\adjustbox{max width=\linewidth}{%
\begin{tabular}{@{}lrcccccc@{}}
\toprule
 & $n$ & \pf & G2 & OPF & B1 & B3 & Tab\\
\midrule
bokmål (char) & & \textbf{1.8} & 20.4 & 39.2 & 27.2 & 25.3 & 35.2\\
nynorsk (char) & & \textbf{1.0} & 28.8 & 59.5 & 35.0 & 27.6 & 39.1\\
mixed (char) & & \textbf{4.9} & 25.8 & 50.8 & 45.6 & 36.5 & 41.6\\
\midrule
Person & 163 & \textbf{0.0} & 6.7 & 49.7 & 0.6 & 6.1 & 35.6\\
Personal place & 58 & \textbf{10.3} & 98.3 & 91.4 & 100 & 93.1 & 96.6\\
Phone & 24 & \textbf{0.0} & 20.8 & 41.7 & 25.0 & 29.2 & 33.3\\
Address & 22 & \textbf{0.0} & 22.7 & 72.7 & 100 & 9.1 & 31.8\\
ID code & 20 & 20.0 & 35.0 & 35.0 & \textbf{10.0} & 35.0 & 55.0\\
National ID & 12 & \textbf{0.0} & 33.3 & 16.7 & 16.7 & 16.7 & 33.3\\
Account & 11 & \textbf{0.0} & 27.3 & 45.5 & 45.5 & 18.2 & 27.3\\
\bottomrule
\end{tabular}}
\end{table}

\section{Why the Gap, and Where Heimdal Loses}\label{sec:why}

\paragraph{What competitors miss.} Three patterns explain most of the gap on European text. First, \emph{context-dependent places}: no competitor separates a home or workplace from a meeting point, so personal places leak almost entirely; masking every place instead would over-mask public places and routes. Second, \emph{national formats}: competitors miss 17 to 33\% of Norwegian national identity numbers and 18 to 46\% of Norwegian account numbers (11 in the set), and OpenAI privacy-filter, with eight categories, has no dedicated class for national identifiers. Third, \emph{names and addresses outside English}: on REDACT, person entity leak is 8.4\% for \pf{} against 12.1 to 68.9\% for the others, and address leak 22.0\% against 29.6 to 99.2\%. Secrets such as passwords and API keys are another strength: \pf{}'s secret entity leak on REDACT is 14.7\%, the lowest of all models (GLiNER2 18.7\%).

\paragraph{Where others lead.}\label{sec:lose} We report the main cases:
\begin{itemize}
\item \textbf{Gretel English}: bardsai v3 leaks 1.5\% against our 2.3\% (significant). It was trained on that dataset's training split. It also has more clean documents there (90.4\% against 86.7\%) and fewer critical misses (47 against 51).
\item \textbf{False-mask}: bardsai v3 masks fewer non-personal characters on several sets (1.03\% against 1.82\% on REDACT). To check that our lead is not just a different operating point, we traced bardsai v3's test-set curve: at false-mask no higher than ours, its lowest character leak is 15.8\% on REDACT and 15.5\% on Gretel multilingual, against our 7.9\% and 11.4\%.
\item \textbf{Critical identifiers on REDACT}: bardsai v1 misses 655 against our 808, mostly identity and case numbers (510 against 660) and cards (87 against 100; Table~\ref{tab:crit}). Of REDACT's 182 card entities, 150 are partial references such as the last four digits; we miss 100 of those and none of the 32 full card numbers. Whether every partial card reference should be masked is a policy question.
\item \textbf{Account numbers without an IBAN shape} (37 of 68 missed on REDACT) and \textbf{dates of birth on Gretel multilingual} (14.3\% entity leak against 1.8\% for GLiNER2).
\item \textbf{Hungarian entity leak} (GLiNER2 16.6\% against 18.3\%).
\item \textbf{Single labels}: GLiNER2 leaks fewer person names on Gretel multilingual (16.0\% against 21.9\% entity leak) and fewer dates of birth on REDACT (2.1\% against 7.2\%) and Gretel English (2.5\% against 9.0\%); OpenAI privacy-filter misses fewer REDACT accounts (30 against 37); bardsai v1 misses fewer nor-check case numbers (2 against 4 of 20).
\item \textbf{Clean documents on REDACT}: fewer than half of REDACT documents (48.1\%) come out fully clean, the best of all models but far from perfect.
\end{itemize}

\begin{table}[t]
\centering
\caption{Critical identifiers missed on REDACT, by class.}\label{tab:crit}
\footnotesize
\begin{tabular}{@{}lrrrr@{}}
\toprule
Class & Total & \textbf{\pf} & GLiNER2 & bardsai v1\\
\midrule
ID codes & 3,491 & 660 & 752 & \textbf{510}\\
Cards & 182 & 100 & 94 & \textbf{87}\\
Secrets & 75 & \textbf{11} & 14 & 25\\
Accounts & 68 & 37 & \textbf{32} & 33\\
\midrule
Total & 3,816 & 808 & 892 & \textbf{655}\\
\bottomrule
\end{tabular}
\end{table}

\section{Limitations}\label{sec:limits}

\paragraph{Benchmarks.} All test sets are synthetic: REDACT and Gretel are machine-generated by third parties, and nor-check was written by an LLM under our annotation guide and checked by a second model; no human has yet reviewed it, and it follows our own definition of personal data (for example personal places), which competitors were not built for. It was written under the annotation guide that defines \pf{}'s labels, so it is closer to \pf{}'s development conditions than to any competitor's; read the size of that gap with this in mind. A human-annotated benchmark of real European prompts, with two native annotators per language and held by someone outside our team, is the next step. The 11 held-out languages are in-distribution and are a sanity check, not a claim. All results are from single runs.

\paragraph{Informed development.} \pf{} was never trained on any test set, and no REDACT or Gretel document was read. For nor-check, individual error snippets were seen during development, so part of the nor-check result is informed. Some development priorities (critical identifier classes, Hungarian, personal places) were also chosen from aggregate per-label benchmark results. Competitors had no such access.

\paragraph{Coverage and policy.} Irish, Maltese and Icelandic are not covered. The standard policy keeps person-linked health, beliefs and criminal data visible, a deliberate trade-off for utility; deployments that handle such data should use the strict policy. Masked text is pseudonymised, not anonymous: indirect details can still identify a person~\cite{lison2021anonymisation}. The placeholder mapping is itself personal data and should be kept only until the answer is restored.

\paragraph{Remaining errors.} Addresses in multilingual finance text, account numbers without an IBAN shape, identity numbers in some REDACT languages and Hungarian are the main weak spots, and the next release targets them.

\section{Conclusion}\label{sec:conclusion}

We presented Bineric \pf{}, a PII masking model for 25 European languages. On REDACT, Gretel multilingual and our own nor-check, it leaves less personal data visible than OpenAI privacy-filter, GLiNER2, bardsai and tabularis (on Gretel English, bardsai v3 leads): about half of OpenAI's leak on the 13 European languages of REDACT, the lowest leak in every one of those languages, and 1.8\% against 23.6\% for the best alternative on nor-check. It also has the most fully clean documents on REDACT, Gretel multilingual and nor-check. The lead holds under a protocol that gives every competitor its reference decoder and a fair operating point, and against bardsai v3 at matched false-mask. The evaluation protocol and nor-check are meant to make such claims checkable. The next step is a human-annotated benchmark of real European prompts.

\section*{Availability}

{\raggedright
Bineric \pf{} 0.3.0 is available through the Bineric API (\url{https://api.bineric.com}): the endpoints \texttt{/v1/privacy/detect}, \texttt{/v1/privacy/mask} and \texttt{/v1/privacy/restore} work in front of any LLM. Runnable examples are at \url{https://github.com/binericai/heimdal-examples}, and a model card with per-language results is at \url{https://huggingface.co/bineric/Heimdal}. The model weights are not released. nor-check is available to researchers on request (\texttt{support@bineric.com}). REDACT and Gretel data are not redistributed.\par}

\section*{Competing Interests}

Umair Mehmood Imam is the founder of Bineric AI, which offers \pf, and an assistant professor at OsloMet. Bineric AI funded this work. It was carried out at Bineric AI and was not part of the author's duties at OsloMet. The nor-check texts were written and annotated with LLMs, as described in Section~\ref{sec:norcheck}. AI tools assisted with drafting and auditing this paper.

\section*{Acknowledgements}

We thank the authors of REDACT and the Gretel datasets for making their benchmarks available, and the developers of the open models compared here for publishing them.

\bibliographystyle{plainnat}
\bibliography{refs}

\end{document}